\UseRawInputEncoding
\documentclass[journal]{IEEEtran} 

\IEEEoverridecommandlockouts

\usepackage{moreverb,url}
\usepackage{caption}

\usepackage[colorlinks,bookmarksopen,bookmarksnumbered,citecolor=red,urlcolor=red]{hyperref}
\newcommand{\photoplaceholder}{{\setlength{\fboxsep}{0pt}%
  \fbox{\parbox[c][1.25in][c]{1in}{\centering\footnotesize Photo}}}}

\usepackage{algorithm}
\usepackage{algpseudocode}
\usepackage{cite}
\usepackage{amsmath,amssymb,amsfonts}
\usepackage{graphicx}
\usepackage{textcomp}
\usepackage[table, dvipsnames]{xcolor}
\usepackage{float}
\usepackage{subcaption}
\usepackage{tabularray}
\usepackage{multirow}
\usepackage{booktabs}
\usepackage{hyperref}
\usepackage{titlesec}
\usepackage{tikz}
\usetikzlibrary{arrows.meta,positioning,calc}
\usepackage[disable]{todonotes}
\DeclareCaptionFont{mysize}{\fontsize{8}{10}\selectfont}
\usepackage{soul}
\usepackage[subtle,tracking=normal]{savetrees} 
\usepackage{balance}

\newcommand\BibTeX{{\rmfamily B\kern-.05em \textsc{i\kern-.025em b}\kern-.08em
T\kern-.1667em\lower.7ex\hbox{E}\kern-.125emX}}

\def\BibTeX{{\rm B\kern-.05em{\sc i\kern-.025em b}\kern-.08em
    T\kern-.1667em\lower.7ex\hbox{E}\kern-.125emX}}

\newcommand{\multilinecomment}[1]{}

\author{Andrea Dal Prete$^{1}$, Michele Brambilla$^{1}$, Georges Jetti$^{1}$, \\Giuseppe Andreoni$^{1,2}$ Francesco Braghin$^{1}$, and Marta Gandolla$^{1}$ 
\thanks{$^{1}$ Department of Mechanical Engineering, Politecnico di Milano, Italy.}
\thanks{$^2$ Bioengineering Laboratory, Scientific Institute IRCCS ``E. Medea'', Bosisio Parini, Lecco, 23842, Italy.}
\thanks{Corresponding author e-mail: {andrea.dalprete@polimi.it}.}}

\begin{document}

\title{Surrogate-Guided Reinforcement Learning for Policy Synthesis in Exoskeleton Assistance}

\maketitle

\begin{abstract}
Reinforcement learning could personalize wearable-robot assistance, but exploration on humans is unsafe, high-fidelity musculoskeletal simulation is costly, and deterministic models miss neuromuscular variability. We propose Surrogate-Guided Reinforcement Learning (SGRL), which trains residual Proximal Policy Optimization policies around established controllers within an action-independent state-transition formulation. The reward combines two surrogates, a physics-based spinal joint moment estimator and an empirical model of electromyography (EMG), discomfort, and preference, allowing training in under five hours on a consumer CPU. Across 16 simulated subjects lifting 5--15~kg, SGRL adapted assistance to payload, reducing mean and peak spinal loads by $8.02 \pm 1.26\%$ and $7.01 \pm 2.53\%$ relative to unassisted lifting. With the AGADE exoskeleton, 12 participants showed preserved kinematics (pelvic tilt $\Delta ROM$ $0.38^\circ$ at 15~kg). The baseline reduced EMG more at 5~kg, whereas at 15~kg SGRL turned an 11.45\% increase in Erector Spinae Longissimus activity into a 6.68\% reduction, with comfort around 4.1/5. SGRL enables efficient discovery of context-aware assistance.
\end{abstract}


\section{Introduction}
\subsection{Background and Motivation}

Back exoskeletons with rigid \cite{ding2024novel}, soft \cite{chung2024lightweight}, and hybrid \cite{kim2024bilateral} architectures have been developed to support physically demanding tasks and reduce musculoskeletal injury risk, and their effectiveness in reducing muscular effort is well documented \cite{Looze2016}. However, robust adaptability, personalized assistance, and widespread deployment remain challenging \cite{DalPrete2025}. Control strategies mostly rely on impedance or admittance control with simple intention-detection mechanisms \cite{Ali}, while learning-based approaches remain underexplored \cite{prete2025computervisionbasedadaptivecontrol}. Evaluations also focus mainly on muscular activity, overlooking complementary biomechanical indicators, such as equivalent joint moments \cite{hamill2014biomechanical,berger2017influence}, and human-centered outcomes, such as perceived discomfort and user preference \cite{DalPrete2025}. These limitations motivate data-driven frameworks that optimize both biomechanical effectiveness and user experience.

Reinforcement Learning (RL) learns control policies through interaction with an environment to maximize cumulative reward \cite{sutton2018reinforcement}. Its success in robotics \cite{He2025,Yan2024}, games \cite{silver2016mastering}, and large-scale model training \cite{ouyang2022training} has motivated its use in wearable robotics, but existing applications mainly target lower-limb devices \cite{luo2024experiment,luo2023robust,luo2021reinforcement}. For back exoskeletons, RL remains largely unexplored, with predictive neuromechanical modelling being more common \cite{almeida2025soft}. Although simulation-based RL frameworks for lower-limb locomotion are emerging \cite{luo2024experiment,leem2026exoplore}, methods addressing multiple biomechanical and human-centered objectives in occupational assistance are still lacking. The main obstacles are the safety risks of trial-and-error exploration on humans \cite{dulac2021challenges}, the computational cost of high-fidelity musculoskeletal simulations, and unstable training in high-dimensional state-action spaces, further complicated by simulation fidelity \cite{tan2018simtoreal}, reward design \cite{peng2018deepmimic}, and hyperparameter selection \cite{henderson2018deep}. Simulation enables safer and more scalable learning \cite{Zhao2020,rao2020rlcyclegan,ouyang2022training}, but equivalent joint moments require computationally intensive biomechanical analyses, perceived discomfort and user preference cannot be obtained from conventional simulations, and simulated muscular activity must be validated against experimental measurements to capture actual human responses \cite{prete2025computervisionbasedadaptivecontrol}. Computationally efficient approaches combining biomechanical predictions with empirical human data are therefore needed.

\subsection{Proposed Contribution}

\begin{figure*}[t]
\centering
\includegraphics[width=\textwidth]{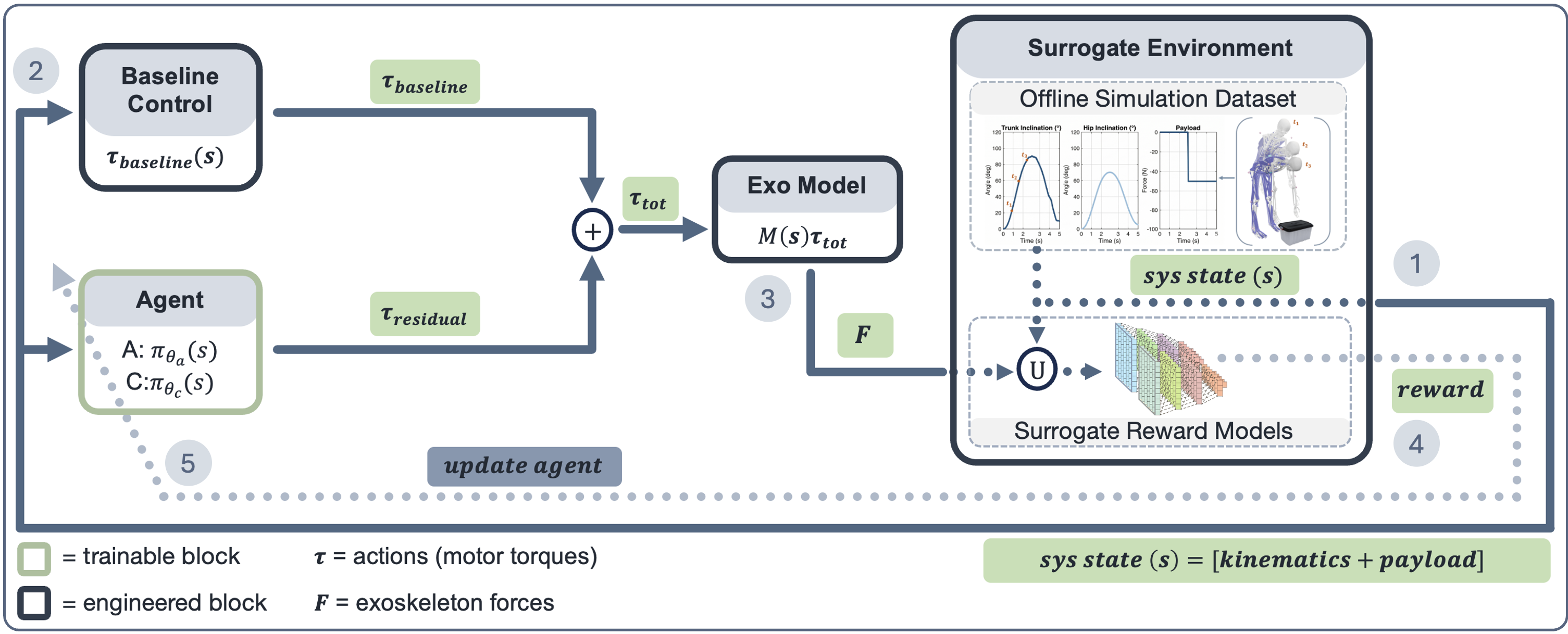}
\caption{SGRL framework architecture. (1) The system state $s_t$ is sampled from an offline dataset of human kinematics and payload information. (2) $s_t$ is fed to a baseline controller, which generates a control torque, and to a residual policy, which applies a corrective action. (3) An exoskeleton model maps the total torque to human--exoskeleton contact forces. (4) These forces, together with $s_t$, are fed to the surrogate reward models, which compute the improvement w.r.t. the baseline in spinal joint moments and composite goodness. (5) After collecting trajectories, PPO updates the actor-critic networks to maximize the return.}
\label{fig:RLframework}
\end{figure*}

To address these limitations, we propose \emph{Surrogate-Guided Reinforcement Learning (SGRL)}, a framework for data-driven optimization of wearable robotic assistance, in which the RL agent is the exoskeleton controller, mapping the human--robot state (kinematics and task information such as payload) to actuator torques. Surrogate and reduced-order models can accelerate policy optimization by approximating system dynamics and rewards \cite{Kennedy2001Bayesian,Ghanem1991Stochastic}, but, used as standalone environments, they can compromise generalization when unconstrained exploration drives the agent beyond the training distribution \cite{yu2020mopo,janner2019whentotrust}.

Inspired by Reinforcement Learning from Human Feedback (RLHF) \cite{ouyang2022training}, which learns reward models of human preferences, SGRL uses offline-trained surrogates that predict physically meaningful biomechanical and human-centered outcomes as rewards. Trained on high-fidelity biomechanical simulations (e.g., OpenSim \cite{delp2007opensim}, AnyBody \cite{damsgaard2006analysis}) and real-world data, they enable continuous optimization without repeated expensive simulations or human-in-the-loop evaluations. Residual policies \cite{silver2018residual,johannink2019residual} further restrict exploration to corrective torques around established handcrafted controllers (e.g., impedance-based), avoiding learning from scratch and mitigating extrapolation beyond the surrogate training domain. Although this may limit global optimality, it offers a practical compromise between policy improvement, computational efficiency, and safety.

Among the objectives SGRL supports, we focus on two complementary ones: (i) equivalent joint loads, assessing biomechanical effectiveness, and (ii) a composite metric of muscular activity, perceived discomfort, and user preference, derived from real-world human--exoskeleton interactions \cite{prete2025computervisionbasedadaptivecontrol}. Policies are optimized offline, translated into synchronized torque trajectories, and evaluated on physical exoskeletons, avoiding online exploration on humans. Our contributions are:

\begin{itemize}
    \item \textbf{SGRL Framework:} an open-source framework for computationally efficient, multi-objective policy optimization, combining biomechanical (e.g., spinal loads) and human-centered (e.g., discomfort) objectives, trainable on consumer-grade hardware without dedicated GPUs.

    \item \textbf{Surrogate Feedback:} released surrogate models, also applicable to other tasks requiring efficient prediction of biomechanical and human-centered outcomes, such as online monitoring.

    \item \textbf{Sim-to-Real Transfer and Open Data:} deployment of policies optimized entirely in simulation on physical exoskeletons, validated in real-world trials, and release of the large-scale simulation dataset.
\end{itemize}

\section{Methods}

\subsection{Problem Formulation and Framework Overview}
\label{subsec:problem_framework}

As shown in Figure \ref{fig:RLframework}, we define the environment using kinematic data and continuous payload time series from the offline biomechanical simulations of Section \ref{subsec:Dataset_Generation}. At each time step $t$, the agent observes a state $s^t$, encoding human kinematics and external load conditions, sampled independently from a fixed offline dataset $D_{rl}$:
\begin{equation}
    s^t \sim D_{rl}.
\end{equation}
Given $s^t$, the deterministic baseline controller $\pi_b$ outputs a motor torque $\tau_b$ and the learning policy $\pi_p$ a residual torque $\tau_p$, yielding the total commanded torque:
\begin{equation}
    \tau^{t}_{tot} = \tau^{t}_b + \tau^{t}_p, \quad \tau^{t}_b=\pi_b(s^t), \quad \tau^{t}_p \sim \pi_p(\cdot \mid s^t).
\end{equation}
A deterministic static-equilibrium exoskeleton model $M$ maps the total torque to human-robot contact forces:
\begin{equation}
    F^t = M(s^t)\tau^t_{\text{tot}}.
    \label{eq:exo_model}
\end{equation}
These forces and $s^t$ are fed to pre-trained surrogate reward models $p_r$:
\begin{equation}
    r^t \sim p_r(r \mid s^t, \tau_{tot}^t),
\end{equation}
which efficiently estimate equivalent joint loads, muscular activation, discomfort, and user preference in place of expensive physics-based evaluations.

Since assistive wearable robots aim to reduce muscular stress while preserving the user's ability to generate movement, we adopt the common occupational-assistance assumption that exoskeleton forces do not significantly alter user kinematics within the operating regime \cite{Hu2025, Schubert2025}, whose validity we discuss in Section \ref{sec:Discussion_RealWorldExperiments}. We thus formulate the problem as an action-independent state transition (exogenous states) Markov Decision Process (MDP) \cite{sutton2018reinforcement, agarwal2022reinforcement}, in which states are sampled from a fixed dataset independently of the agent's actions ($s^{t+1} \sim p_s(s \vert{} s^t)$); since our reward models require a multi-step temporal window, current actions still affect future rewards. When the device actively modifies human motion, as in rehabilitation, this assumption no longer holds, and a standard MDP with action-dependent state transitions can be adopted instead:
\begin{equation}
    s^{t+1} \sim p_s(s \mid a^t, s^t).
\end{equation}

The framework is modular and extensible to other wearable robotics applications, requiring only an offline kinematic dataset ($D$), or state-transition dynamics $p_s$ for the standard MDP; an optional baseline controller ($\pi_b$), around which $\pi_p$ learns residual corrections; an exoskeleton model ($M$); and surrogate reward models ($p_r$).

\subsection{Dataset Generation}
\label{subsec:Dataset_Generation}

We build a large-scale offline hybrid dataset, combining real-world experimental data and simulations generated \emph{a priori}, to train the surrogate reward models and optimize the RL policy without a live simulator, ensuring computational efficiency, safety, and consistency throughout the pipeline. Formally:
\begin{equation}
    D = D_{sim} \cup D_{comp},
\end{equation}
where $D_{sim}$ contains biomechanical simulation data derived from real-world human kinematics, and $D_{comp}$ encodes human-centered perceptual and physiological responses from real exoskeleton users.

\paragraph{Symmetric Lifting Biomechanical Simulation Data}

$D_{sim}$ contains high-fidelity time series of human kinematics, external forces, and internal joint loads, generated in OpenSim \cite{delp2007opensim} using the validated musculoskeletal model strategy and symmetric lifting kinematics from Kim et al. \cite{kim2024bilateral}. Using real-world kinematic data from 16 subjects, we apply exoskeleton forces at the contact points defined by the static-equilibrium model (Section~\ref{subsec:exo_model}) and payload forces at the wrists. To cover diverse task demands and assistance levels, we combine four general control strategies (simple impedance, proportional, and constant-torque strategies), four impedance-gain scaling levels (0, 0.5, 1.0, 1.5), and four payloads (0, 5, 10, 15~kg) for all subjects and two exoskeleton models (\cite{ROVEDA2020102991, ding2024novel}), obtaining 2048 symmetric lifting trials. The dataset, available in the supplementary materials, contains over 80 hours of motion data and external and internal forces sampled at 100~Hz (nearly 60~GB).

$D_{sim}$ is used both to train the biomechanical surrogate and to provide realistic state sequences for policy optimization; for the latter, we retain only kinematic and task-related variables (i.e., payload), discarding simulated exoskeleton forces, since the optimized controller generates the torques during training (Section~\ref{subsec:control_strategy}). To prevent information leakage, we partition it into three disjoint subsets:
\begin{equation}
    D_{sim} = D_{train} \cup D_{rl} \cup D_{test},
\end{equation}
using $D_{train}$ (50\%) exclusively for supervised training and validation of the biomechanical surrogate, $D_{rl}$ (25\%) to sample states during policy optimization (Section~\ref{subsec:problem_framework}), and $D_{test}$ (25\%) to evaluate out-of-sample policy performance.

\paragraph{Composite Goodness Data}

$D_{comp}$ represents quantities not directly available from biomechanical simulations: perceived discomfort, user preference, and muscle activation, which some simulation environments provide but is often not considered fully reliable. These variables depend on the payload and the exoskeleton assistance level. In \cite{prete2025computervisionbasedadaptivecontrol}, we defined an optimization space quantifying the goodness of each state-action pair $(s,\tau)$, i.e., of an assistance level for a given payload, relative to the user's calibrated baseline, by combining discomfort, user preference, and EMG reduction.

To integrate it into SGRL, we adopt Knowledge Distillation (KD) \cite{hinton2015distilling}, using the Gaussian Process (GP) from \cite{prete2025computervisionbasedadaptivecontrol} as a teacher: we densely sample payload-assistance pairs and query the GP for scalar composite goodness values, on which we train a lightweight multi-layer perceptron (MLP) student (Section~\ref{sec:Surrogate_Reward_Models}), enabling rapid, differentiable reward evaluation without GP inference or human-in-the-loop assessment. Although these samples are synthetic, the underlying space derives from real-world feedback and EMG measurements, thus encoding human knowledge about effective and acceptable assistance.

\subsection{Baseline Control Strategy}
\label{subsec:control_strategy}

As starting points for optimization, we implement simplified baseline controllers for two exoskeleton models \cite{ROVEDA2020102991,ding2024novel} and one commercial device \cite{agadexo_lowback}, all included in the open-source SGRL framework. We focus here on the Agadexo Lowback, used in our experiments. Inspired by \cite{BARSOMIAN202429}, our \textit{Baseline Controller} estimates the upper-body gravitational torque as:
\begin{equation}
    \tau^{t_k}_w = m_w g l_w \sin(\theta^{t_k}_{w}),
\end{equation}
where $m_w$ is the scaled effective upper-body mass, $g$ gravitational acceleration, $l_w$ the trunk lever arm, and $\theta^{t_k}_{w}$ the trunk inclination. A Finite State Machine (FSM) identifies flexion and extension using hysteresis thresholds ($\theta_{\mathrm{bend}},\theta_{\mathrm{stand}}$), producing $\alpha^{t_k}_w\in\{0,1\}$, and the reference assistance torque is:
\begin{equation}
    \tau^{t_k}_\mathrm{ref} = \beta \alpha^{t_k}_w \tau^{t_k}_w,
\end{equation}
where $\beta$ is the assistance gain. A third-order polynomial smoothstep ensures $C^1$ torque continuity at FSM transitions. To reproduce hardware constraints, the final torque is bounded by posture-dependent limits:
\begin{equation}
    \tau^{t_k}_\mathrm{ass} \in
    [\tau_{\mathrm{min}}(\theta^{t_k}_w),
    \tau_{\mathrm{max}}(\theta^{t_k}_w)],
\end{equation}
derived from the manufacturer's validated test-bench models (numerical values withheld as proprietary).

\subsection{Exoskeleton Model}\label{subsec:exo_model}

\begin{figure}[htbp]
    \centering
    \includegraphics[width=0.8\linewidth]{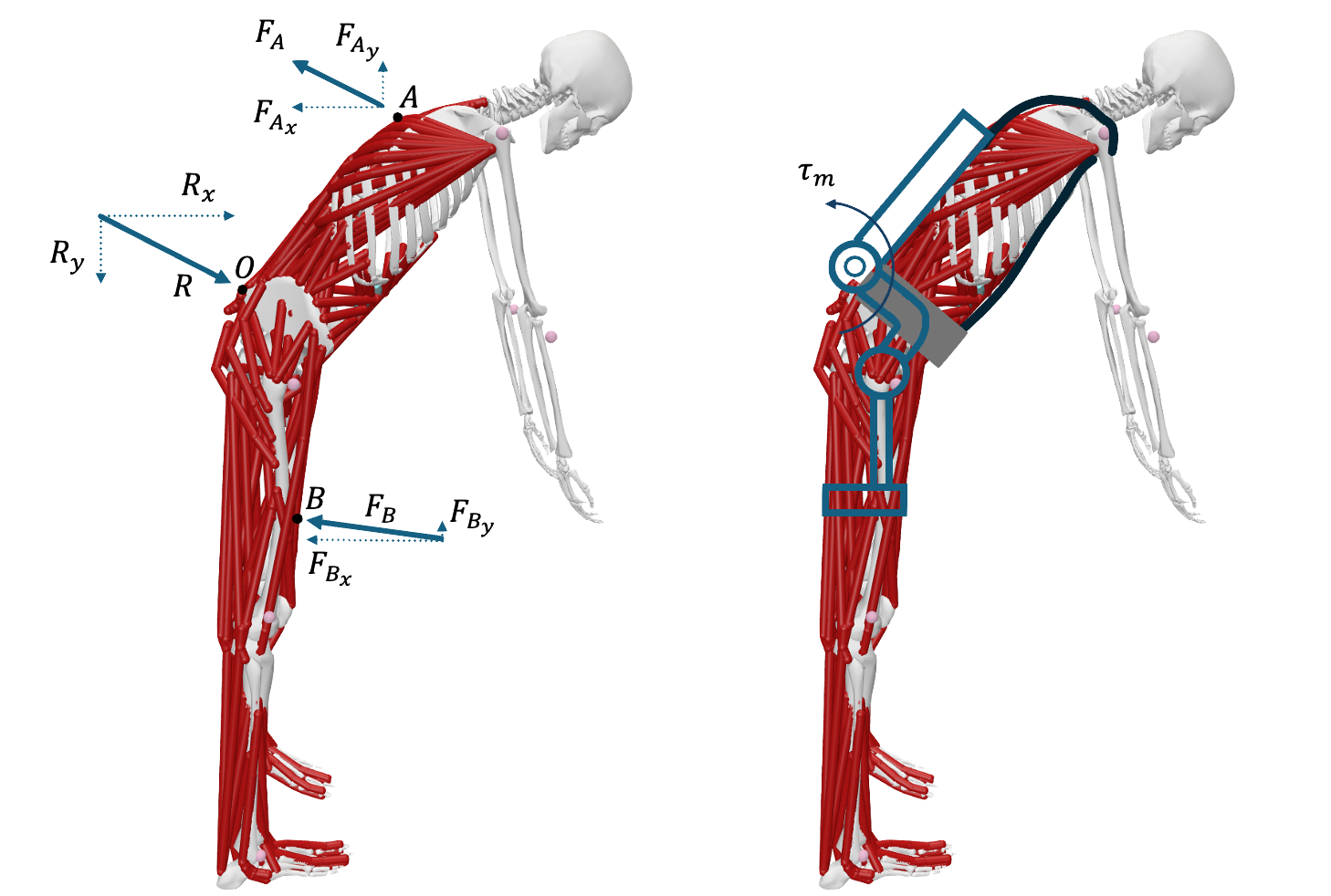}
    \caption{Schematic representation of the static-equilibrium model adopted for the Agadexo Lowback exoskeleton.}
    \label{fig:exo_model}
\end{figure}

The mapping $M$ in \eqref{eq:exo_model} relates actuator torques to human--exoskeleton contact forces, which determine the resulting joint loads. We derive it by enforcing moment and force equilibrium at the actuated joints and contact interfaces of the exoskeleton structure, as illustrated in Figure~\ref{fig:exo_model} for the Agadexo Lowback, following \cite{kim2024bilateral}.

For posture-dependent geometries, as in \cite{ROVEDA2020102991, BARSOMIAN202429}, contact-point positions and moment arms vary with the user's state and are parameterized through suitable posture variables. For the Agadexo Lowback, we use pelvis tilt, since the lumbopelvic rhythm couples pelvic rotation with trunk flexion \cite{tafazzol2014lumbopelvic} and pelvis tilt can be measured with a single sensor at the sacrum, yielding the state-dependent mapping $F=M(s)\tau$. The same principles were applied to the exoskeletons in \cite{ding2024novel} and \cite{ROVEDA2020102991}, included in dataset generation to diversify surrogate training data across device architectures. The resulting forces are implemented as point contact forces in OpenSim \cite{delp2007opensim}, following Kim et al. \cite{kim2024bilateral}.

\subsection{Surrogate Reward Models Design}
\label{sec:Surrogate_Reward_Models}

\subsubsection{Equivalent Joint Loads Estimator}
\label{subsubsec:Spinal_loads_estimator}

We train a data-driven surrogate on $D_{{train}}$ to predict equivalent spinal joint moments from human joint angles, payload, and external exoskeleton forces, estimating bending moments at the L3-L4 and L4-L5 segments, which are strongly associated with lower back loading, injury risk, and muscular effort \cite{Matijevich2021}. We benchmark five time-series architectures: Long Short-Term Memory (LSTM) networks \cite{mundt2021comparison}, Temporal Convolutional Networks (TCN) \cite{molinaro2024task}, the transformer-based PatchTST \cite{nie2022time}, a hybrid PatchTST-TCN, and a Multilayer Perceptron. Based on Section~\ref{subsec:spinal_joint_estimator_training}, we select the TCN for its balance of accuracy, convergence stability, and computational efficiency.

\subsubsection{Composite Goodness Estimator}
\label{subsubsec:Composite_goodness_estimator}

The second reward component is the MLP distilled \cite{hinton2015distilling} from our EMG- and preference-based GP model \cite{prete2025computervisionbasedadaptivecontrol}, ensuring full reward-model differentiability. During policy optimization, it estimates composite goodness from the payload ($P_{yl}$) and the normalized assistance metric ($A_s$):
\begin{equation}
A^t_s = 100 + 100 \cdot\!\left(
\frac{|\tau^t_{tot}| - |\tau^t_b|}
{|\tau^t_b|}
\right),
\end{equation}
where $\tau_b$ and $\tau_{tot}$ are the baseline and total torques, so that $A_s$ expresses the relative change in torque magnitude, with $100$ representing baseline assistance. The resulting smooth reward penalizes both insufficient and excessive assistance for a given payload.

\subsection{Multi-Objective Reward Formulation}
\label{subsubsec:reward_formulation}

Reward design critically shapes RL behavior~\cite{henderson2018deep}. We combine spinal load reduction and composite goodness into a scalar reward measuring improvements over the baseline through bounded, Gaussian-shaped terms~\cite{peng2018deepmimic}:
\begin{equation}
g_k(l) = \exp\left(-\frac{\lVert l - \mu_k \rVert^2}{2\sigma_k^2}\right), \quad k \in \{y, J\},
\end{equation}
where $\mu_k$ and $\sigma_k$ define the target and the sensitivity, set such that $g_k(l)\approx0.37$ when matching the baseline: $\mu_y=0$, $\sigma_y=140.0$ for spinal loads and $\mu_J=1$, $\sigma_J=0.4$ for composite goodness. The instantaneous reward is:
\begin{equation}
r^t = w_1 \left[g_y\left(y^t_{tot}\right) - g_y\left(y^t_{b}\right)\right]
+ w_2 \left[g_J\left(J^t_{tot}\right) - g_J\left(J^t_{b}\right)\right],
\end{equation}
where subscripts $tot$ and $b$ denote the baseline plus the learned policy and the baseline alone, respectively. We set $w_1=0.1$ and $w_2=0.9$, prioritizing composite goodness, which already captures muscular effort. The agent maximizes the discounted return:
\begin{equation}
R(\zeta) = \sum_{t=1}^{T} \gamma^{t-1} r_t,
\end{equation}
where $\gamma\in(0,1]$ is the discount factor, $T$ the time horizon, and $\zeta$ the trajectory.

\subsection{Agent Learning Algorithm}
\label{subsec:Agent_Learning_Architecture}

We optimize the policy using Proximal Policy Optimization (PPO) \cite{schulman2017proximal}, whose clipped surrogate objective prevents large, destabilizing updates and, in SGRL, also discourages reward exploitation by limiting actions that deviate excessively from the surrogates' training distribution. Actor and critic receive the same state vector $s$ (Section~\ref{subsec:problem_framework}); the actor outputs a continuous residual motor torque, while the critic estimates the expected return. We implement PPO using Stable-Baselines3 \cite{stablebaselines3}.

\subsection{Safety Measures}
\label{subsec:SafetyMeasures}

In addition to residual learning and PPO's clipped updates, we constrain motor torques to $[0, 33.9]$~Nm, corresponding to the $99^{\text{th}}$ percentile of the biomechanical training distribution and respecting hardware limits, thus bounding excessive actions and exploration beyond the surrogates' training domain. Tests at very high lifting speeds and with strong measurement noise confirmed stable behavior without unsafe torques (Figure~\ref{fig:PolicyOpenSimPerformance}).

\section{Experiments}

\subsection{SGRL Optimization}

\subsubsection{Policy Learning}

We optimize the policy by replaying offline trajectories from $D_{rl}$ (25\% of $D_{sim}$; Section~\ref{subsec:Dataset_Generation}), comprising symmetric lifting recordings from 16 subjects with payloads of 0, 5, 10, and 15~kg. Excluding the unloaded condition yields 48 scenarios (16 subjects $\times$ 3 payloads), each assigned a separate parallel environment, exposing the agent to diverse loading and kinematic conditions and promoting robustness through domain randomization~\cite{slaoui2020robustvisualdomainrandomization,10309220}.

Although SGRL supports learning from scratch, we observed that this often produces unnatural and potentially unsafe behavior, consistent with previous findings~\cite{heess2017emergence}. We therefore use residual learning~\cite{silver2018residual} to refine the \textit{Baseline Controller} (Section~\ref{subsec:control_strategy}), summing the baseline and residual torques and clipping the result as described in Section~\ref{subsec:SafetyMeasures}. The state observation ($s$) comprises pelvis tilt ($\theta_{tilt}$), pelvis angular velocity ($\dot{\theta}_{tilt}$), and payload gravitational force ($P_{yl}$). Before real-world testing, we evaluate the policy in OpenSim on the held-out $D_{test}$ dataset, comparing baseline and residual assistance against the unassisted condition for all three non-zero payloads.

\subsection{Hardware Platform}

We train surrogates and policies on an Apple M3 (8-core CPU, 10-core GPU, 24~GB unified memory), completing policy optimization in under five hours on the CPU alone; parallelization on dedicated hardware could reduce this to under one hour. The resulting lightweight multilayer perceptron can also run on embedded computers such as a Raspberry Pi.

For real-world validation, we use the commercial Agadexo Lowback \cite{agadexo_lowback}, an occupational back-support exoskeleton that reduces lumbar strain during repetitive material handling through a semi-active (quasi-active) mechanism, in which electric motors preload integrated springs according to the user's kinematics, providing up to $50$~Nm of hip support. Its continuously adjustable torque allows us to treat it as fully active within our framework. Onboard sensors and proprietary motion-recognition algorithms synchronize assistance with the lifting cycle.

We bypassed the proprietary controller, implementing the strategy of Section~\ref{subsec:control_strategy} as the \textit{Baseline Controller} condition. Rather than running real-time online inference, we evaluated the policy offline on the standardized kinematic velocity profiles prescribed for the trials and hardcoded the resulting optimized torque trajectories onto the device. This provided a rigorous validation sandbox to safely test novel assistance strategies and standardized movement dynamics across subjects, isolating the biomechanical impact of the new torque profiles.

\subsection{Exoskeleton Deployment and Real-World Experiments}
\label{subsec:ExperimentsTraining&Validation}

We evaluated SGRL-derived assistance on the AGADE exoskeleton with 12 healthy subjects, following established guidelines for human-subject research \cite{Julious}. Inclusion criteria were: age $18$-$65$ years, height $160$-$200$~cm, ability to provide informed consent and safely perform lifting tasks, and no previous low-back injury or other self-reported musculoskeletal conditions. Experiments took place at the WECOBOT Laboratory (Politecnico di Milano, Lecco campus) and were conducted in accordance with the Declaration of Helsinki. The experimental protocol was approved by the Research Ethics Committee of Politecnico di Milano (approval no. 1/2026, issued on 22 January 2026). Participants had a mean age of $26.33\pm3.04$ years, height of $176.08\pm8.67$~cm, and weight of $71.21\pm9.61$~kg.

Participants repeatedly lifted a box from the floor using symmetric stoop lifting at $0.125$~Hz (one cycle every 8~s), paced by an external GUI, with 5, 10, and 15~kg payloads under three randomized conditions: No Exoskeleton (NE), Baseline Control (BC), and Optimized Control (OC).

Muscle activation and kinematics were recorded with 10 wireless surface EMG sensors with integrated IMUs (Trigno Avanti, Delsys): eight recorded both signals bilaterally from the Erector Spinae Longissimus (ESL), Erector Spinae Iliocostalis (ESI), Rectus Femoris (RF), and Biceps Femoris (BF), while two on the pelvis and C7 vertebra recorded kinematics only. Following \cite{Konrad}, EMG signals were bandpass-filtered (20-450~Hz), rectified, and processed with a 300~ms sliding RMS window. For each six-cycle activity, we extracted mean and peak activation and computed their percentage reductions under BC and OC relative to NE for each payload.

For kinematics, we aligned sensor quaternions to a static standing calibration and used Euler angles to estimate pelvis tilt and relative hip and trunk flexion. Lifting cycles were segmented using pelvis tilt peaks and normalized to $0$--$100\%$. To assess the kinematic invariance assumption of the action-independent state transition MDP, we computed the change in range of motion ($\Delta$ROM) between synchronized assisted and unassisted trajectories.

Finally, participants rated comfort, movement restriction, and acceptability on 5-point Likert scales, following our composite goodness framework \cite{prete2025computervisionbasedadaptivecontrol}, as well as perceived assistance alignment and timing, and localized back and leg exertion on the Borg CR10 scale \cite{borg1982psychophysical}.

\subsection{Statistical Analysis}

We used Linear Mixed-Effects Models with Subject ID as a random effect to account for repeated measures and inter-subject variability. Separate models evaluated simulated and real-world outcomes: mean and peak spinal load reductions; kinematic deviations (Mean Absolute Difference and $\Delta$ROM); mean and peak EMG reductions by muscle and muscle group; and subjective ratings (Composite Comfort, Timing Assistance, and Borg CR10). Control Strategy (BC, OC) and Payload (5, 10, 15~kg) were fixed effects, with Anatomical Joint, Muscle Group, and, for simulations with different exoskeleton models, Exoskeleton Architecture as additional fixed effects where applicable. Statistical significance was set at $p < 0.05$.

\section{Results}
\subsection{Surrogate Models Training}
\label{subsec:spinal_joint_estimator_training}

\begin{table*}[t]
\centering
\caption{Performance comparison of surrogate models for spine load estimation. Root Mean Squared Error (RMSE) quantifies prediction error; the generalization gap is $Gap = RMSE_{val} - RMSE_{train}$, where values near zero indicate consistent training and validation performance, positive values suggest overfitting, and negative values typically reflect dropout active during training but disabled during validation. Inference times are averaged per sample over the 95,840-sample test set (batches of 512, Apple M3, 24~GB RAM). Best values in bold, second-best underlined.}
\label{tab:model_comparison}
\begin{tabular}{c l c c c c c c c}
\hline
\textbf{Rank} & \textbf{Architecture} & \textbf{Params.} & \textbf{Train Time (s)} & \textbf{Inference Time (ms/sample)} & \textbf{Train RMSE} & \textbf{Val RMSE} & \textbf{Test RMSE} & \textbf{Generalization Gap} \\
\hline
1 & TCN & \textbf{51,186} & \underline{2990.77} & 0.0246 & 3.5009 & 2.8002 & \underline{2.5138} & \underline{-0.7007} \\
2 & MLP & 55,794 & \textbf{1795.55} & \textbf{0.0033} & 6.5437 & \textbf{2.6550} & \textbf{2.4729} & -3.8887 \\
3 & LSTM & 56,498 & 4696.50 & \underline{0.0166} & \underline{3.3045} & \underline{2.6872} & 4.1728 & \textbf{-0.6173} \\
4 & PatchTST-TCN & \underline{52,338} & 4579.64 & 0.0526 & 10.7782 & 7.1215 & 6.5973 & -3.6567 \\
5 & PatchTST & 52,850 & 6120.49 & 0.0445 & \textbf{2.8128} & 15.1809 & 12.9878 & 12.3681 \\
\hline
\end{tabular}
\end{table*}

Table~\ref{tab:model_comparison} compares the five architectures, trained on the Apple M3 10-core GPU. The MLP achieved the lowest test RMSE ($2.4729$) and fastest training and inference ($1795.55$~s; $0.0033$~ms/sample), closely followed by the TCN (RMSE $=2.5138$; $2990.77$~s; $0.0246$~ms/sample), while the LSTM yielded a higher test RMSE ($4.1728$) and longer training ($4696.50$~s). However, the MLP's validation performance fluctuated during the final epochs, whereas the TCN and LSTM converged more smoothly and stably. The transformer-based architectures performed substantially worse: PatchTST overfit despite the lowest training RMSE, reaching a test RMSE of $12.9878$ with the longest training time ($6120.49$~s), while PatchTST-TCN improved test RMSE to $6.5973$ but had the slowest inference ($0.0526$~ms/sample). We therefore selected the TCN for its balance of predictive accuracy and convergence stability, despite the MLP's marginally lower test error and faster inference. In contrast, a simple MLP sufficed for the Composite Goodness Estimator, indicating that its optimization landscape does not require a more complex architecture.

\begin{figure}[htbp]
\includegraphics[width=1\linewidth]{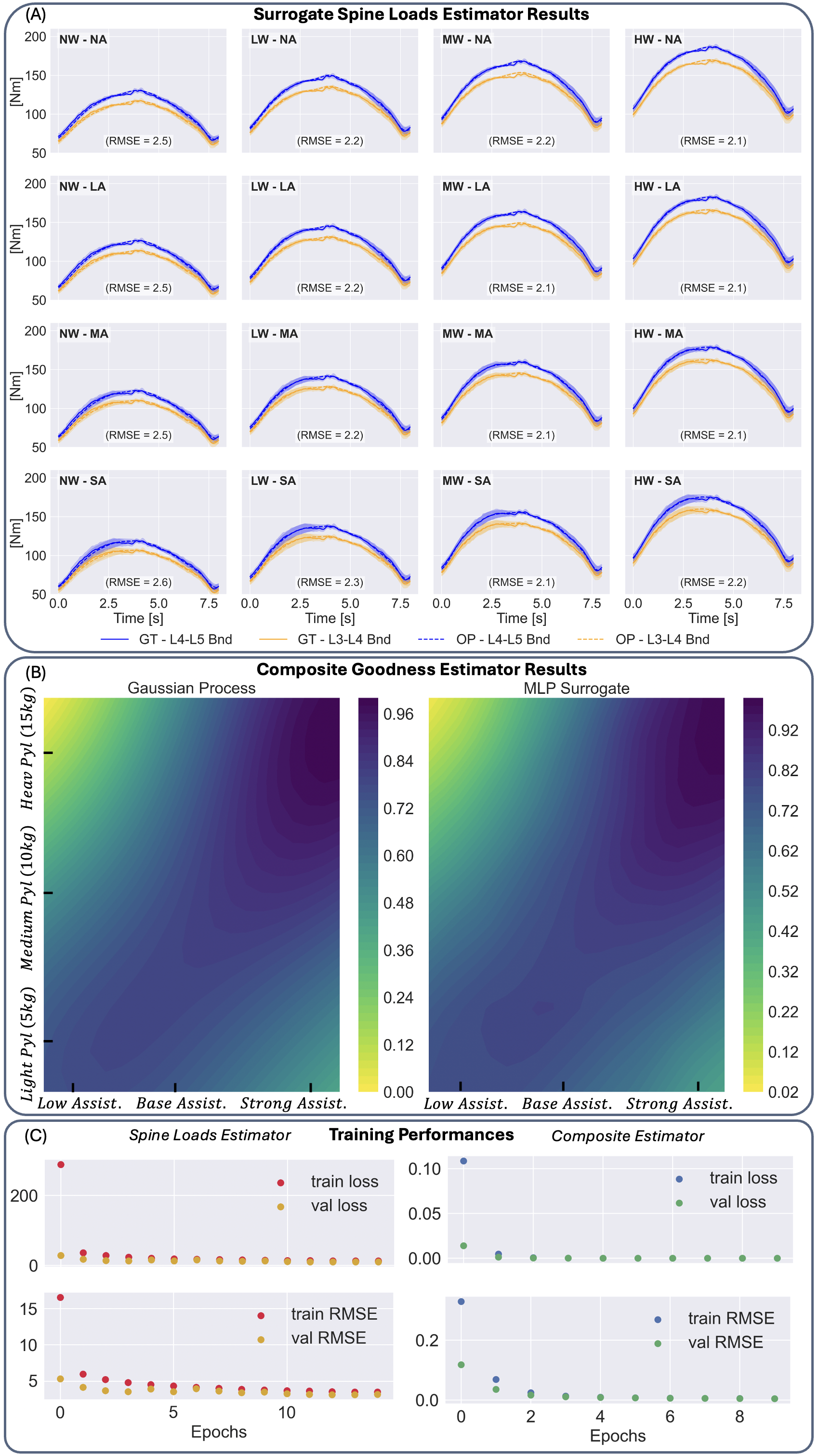}
\caption{(A)-Surrogate Joint Moment Estimator test on a representative subject (NW, LW, MW, HW: no, light, medium, heavy weight; NA, LA, MA, SA: no, low, medium, strong assistance). (B)-Composite Goodness Estimator optimization space reproduction test. (C)-Training performance of the Joint (left) and Composite (right) surrogates.}
\label{fig:Surrogate_Training}
\end{figure}

Figure~\ref{fig:Surrogate_Training}-C shows the training and validation curves. Figure~\ref{fig:Surrogate_Training}-A presents TCN predictions for a representative subject across assistance levels (0 to $+50\%$ relative to baseline), payloads (0--15~kg), and an 8~s lifting cycle, while Figure~\ref{fig:Surrogate_Training}-B compares the GP and MLP surrogates across 5--15~kg payloads and 50\%-150\% of baseline assistance.

\subsection{Simulation-based Training and Validation}

\begin{figure}[htbp]
\centering
\includegraphics[width=1\linewidth]{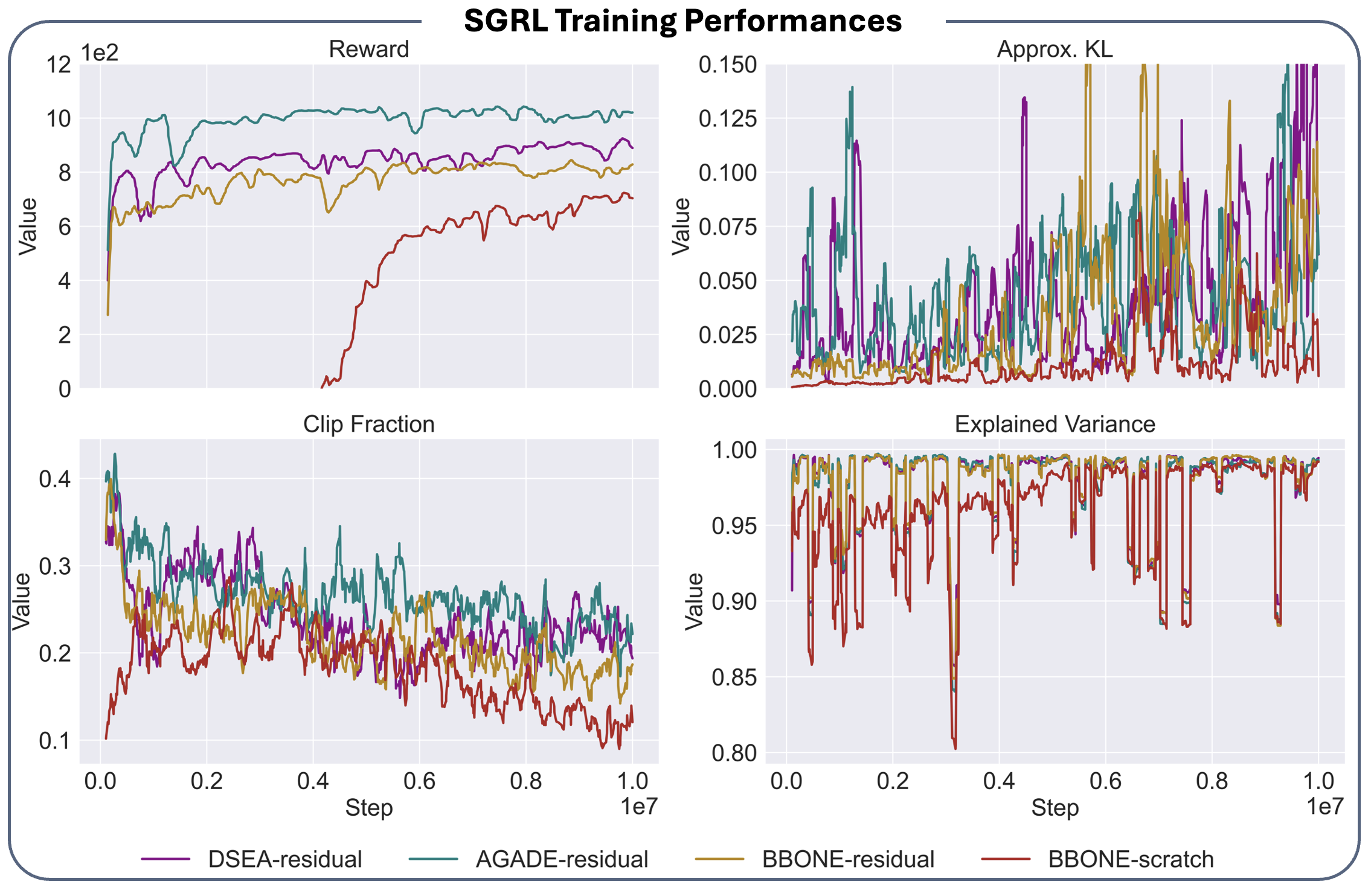}
\caption{Learning performance of residual and scratch policies with different exoskeleton models.}
\label{fig:PolicyTraining}
\end{figure}

Figure~\ref{fig:PolicyTraining} compares the learning curves of residual policies for BBONE \cite{ROVEDA2020102991}, DSEA \cite{ding2024novel}, and AGADE \cite{agadexo_lowback}, each built on a simplified baseline included in our open-source implementation, with a general policy trained from scratch. Although all achieve increasing rewards, the general policy produced unstable, unnatural torques at test time, whereas residual learning preserved physically plausible behavior, supporting the need for expert-designed baselines. Despite differences in torque profiles, all residual policies exhibit similar behavior. Using lightweight surrogate feedback instead of repeated high-fidelity simulations, the entire pipeline runs in under five hours on the Apple M3 CPU, without the dedicated GPU infrastructure typically required by musculoskeletal RL frameworks.

\begin{figure*}[htbp]
\centering
\includegraphics[width=1\linewidth]{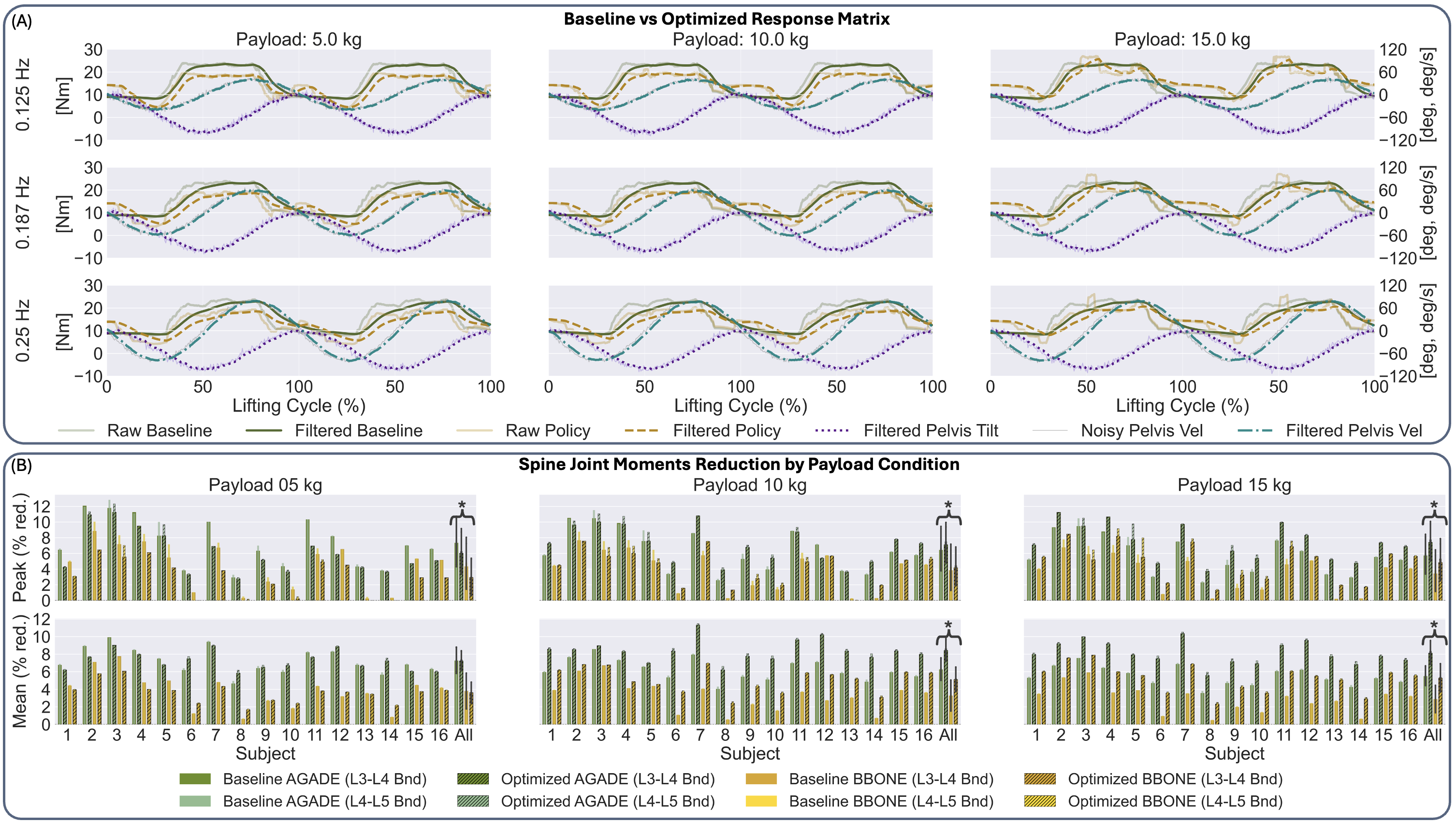}
\caption{(A)-Stress test on the baseline and residual policies; the resulting positioning in the composite goodness optimization space is shown at \href{https://youtu.be/x5OnGbmKFt0}{CompositeGoodnessValidation}. (B)-OpenSim joint moment reduction w.r.t. the no-exoskeleton condition for Baseline (Base) and Optimized (Pol) assistance on 16 subjects. L3-L4/L4-L5 Bnd: bending moment at the indicated vertebra. Asterisks (*) denote significant differences between Base and Pol (Linear Mixed-Effects Models, $p < 0.05$).}
\label{fig:PolicyOpenSimPerformance}
\end{figure*}

To assess robustness, we tested the policy under out-of-distribution conditions, increasing lifting speeds beyond the training samples and injecting strong noise into the simulated kinematics, after applying an Exponential Moving Average (EMA) to both controllers as done before deployment. Figure~\ref{fig:PolicyOpenSimPerformance}-A shows smoother, lower torques at higher speeds and stable residual-policy outputs despite noisy inputs.

In the composite goodness optimization space (simulation: \href{https://youtu.be/x5OnGbmKFt0}{CompositeGoodnessValidation}), the policy favors optimal heatmap regions, reducing assistance at light payloads and increasing it as payload rises. It first increases torque at the beginning and end of the lifting cycle, progressively extending this increase toward peak trunk flexion under heavier loads.

On the held-out $D_{test}$ dataset (16 virtual subjects), the residual policy reduces mean and peak spinal loads relative to no assistance (Figure~\ref{fig:PolicyOpenSimPerformance}-B): by $8.02 \pm 1.26\%$ and $7.01 \pm 2.53\%$ for AGADE, and by $4.71 \pm 1.54\%$ and $4.12 \pm 2.49\%$ for BBONE. Linear Mixed-Effects modeling revealed payload-specific dynamics: at 5~kg, the policy provided significantly less peak reduction than the baseline ($p < 0.001$), whereas at 10 and 15~kg it scaled its assistance, significantly outperforming the baseline in both mean and peak reductions ($p < 0.001$). This reflects the reward's balance between composite goodness and biomechanical effectiveness, prioritizing comfort at lighter loads and support at heavier loads.

\subsection{Real World Experiments}

\begin{figure*}[htbp]
\centering
\includegraphics[width=1\linewidth]{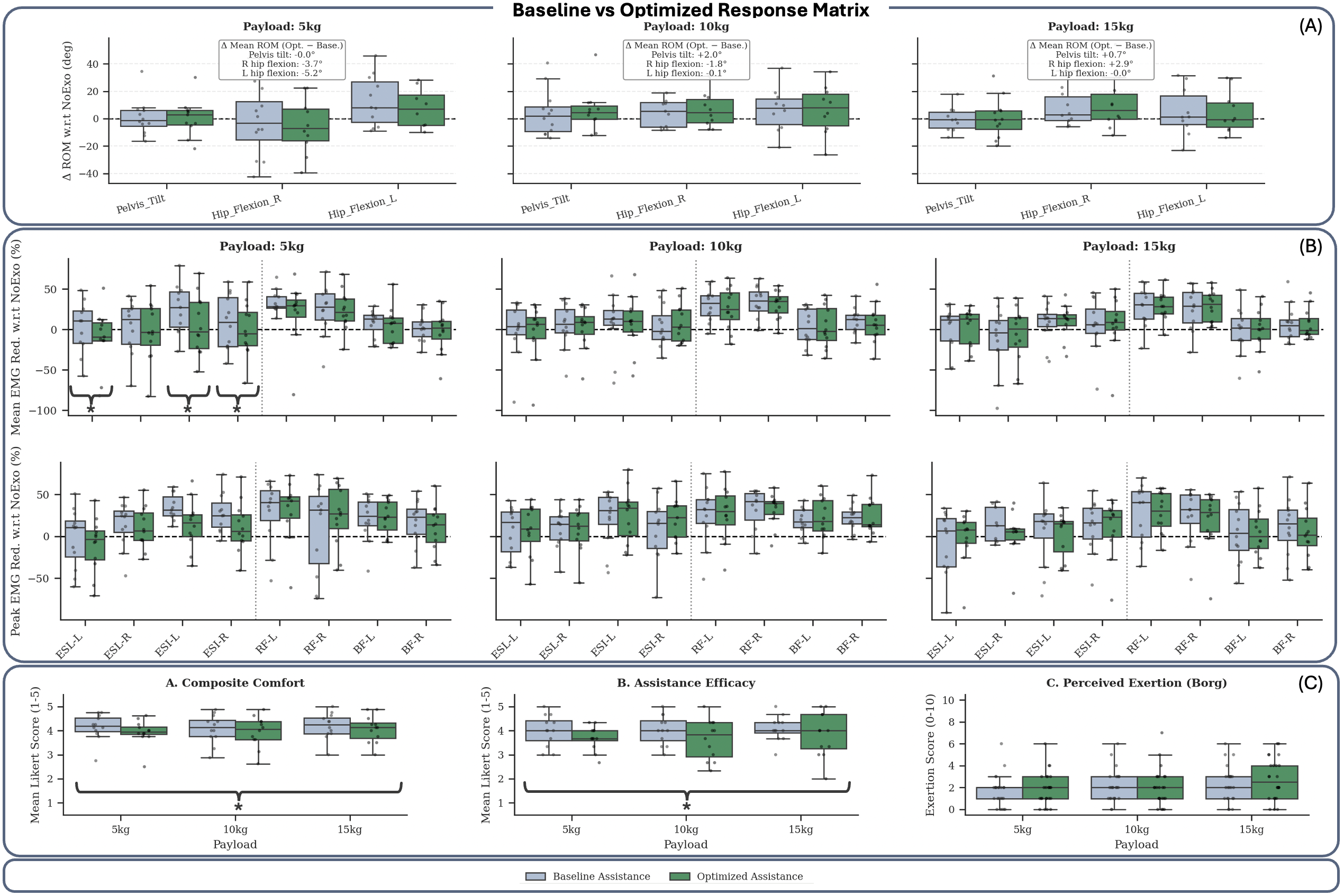}
\caption{Real-world results for 12 participants lifting 5, 10, and 15 kg under Baseline Control (BC) and Optimized Control (OC). (A)-Change in range of motion (ΔROM) of pelvis tilt and right and left hip flexion relative to No Exoskeleton (NE), testing the kinematic invariance assumption. (B)-Mean (top) and peak (bottom) EMG reduction relative to NE for back muscles (left of the dotted line: Erector Spinae Longissimus, ESL, and Iliocostalis, ESI) and leg muscles (right), left (L) and right (R); positive values indicate lower activation than NE. (C)-Ratings of composite comfort (1–5), assistance timing (1–5), and perceived back exertion (Borg CR10, 0–10). Boxes show median and interquartile range; dots show individual participants. Asterisks (*) denote significant differences between BC and OC (Linear Mixed-Effects Models, $p < 0.05$).}
\label{fig:PolicyRealWorldPerformance}
\end{figure*}

Kinematic results (Figure~\ref{fig:PolicyRealWorldPerformance}-A) support the kinematic invariance assumption of our action-independent state transition MDP formulation, as movement amplitude remained largely uncompromised under both strategies. Linear Mixed-Effects Models found no significant difference in $\Delta$ROM between BC and OC ($p = 0.722$). At 15~kg, mean pelvis tilt $\Delta$ROM was close to zero for both BC ($-0.31^\circ$, SD $=8.97^\circ$) and OC ($0.38^\circ$, SD $=14.48^\circ$). Mean Absolute Difference (MAD) analysis revealed a statistically significant but practically minor increase in deviation for OC ($p = 0.013$, mean increase $\sim2.2^\circ$), e.g., pelvis tilt MAD at 10~kg of $9.56^\circ$ (SD $=7.00^\circ$) for BC and $12.13^\circ$ (SD $=10.74^\circ$) for OC, indicating timing or offset shifts rather than substantial disruption of movement patterns. Although hip kinematics showed greater inter-subject variability, OC preserved movement amplitude comparably to BC, with an identical mean left hip flexion $\Delta$ROM of $4.74^\circ$ at 15~kg.

EMG results (Figure~\ref{fig:PolicyRealWorldPerformance}-B) reveal a payload-dependent crossover in assistance efficacy. At 5~kg, muscle-group Linear Mixed-Effects Models showed significantly greater mean lower back EMG reductions under BC than OC ($p = 0.019$), driven by muscles such as the left Erector Spinae Iliocostalis ($p = 0.001$; $25.80\%$, SD $=30.43\%$ for BC versus $5.47\%$, SD $=36.44\%$ for OC). This deficit was overcome as payload increased: at 15~kg, OC achieved higher median reductions in mean back muscular effort and performed comparably to BC across the lower back group ($p = 0.686$). Notably, mean right Erector Spinae Longissimus activation increased by $11.45\%$ (SD $=39.34\%$) under BC relative to NE, whereas OC turned this into a $6.68\%$ reduction (SD $=33.87\%$; $p = 0.191$). The Rectus Femoris showed positive mean EMG reductions under both controllers at all payloads (e.g., at 10~kg, left RF: $29.96\%$, SD $=19.85\%$ for BC; $26.18\%$, SD $=25.46\%$ for OC), suggesting that spinal unloading did not induce compensatory quadriceps-dominant lifting.

Subjective ratings (Figure~\ref{fig:PolicyRealWorldPerformance}-C) indicate a slight but significant preference for the more predictable BC, particularly at lower payloads. Overall Composite Comfort decreased marginally under OC ($p = 0.008$; at 15~kg, $4.19$, SD $=0.54$ for BC versus $4.06$, SD $=0.56$ for OC), and Timing Assistance ratings similarly favored BC ($4.08$, SD $=0.51$ versus $3.83$, SD $=0.93$; main effect $p = 0.008$), suggesting minor perceptual friction with the optimized torque timing. Nevertheless, OC maintained high acceptability, with composite ratings near or above 4/5 at all payloads. Borg CR10 back exertion remained relatively low, reaching $3.08$ (SD $=1.88$) for OC and $2.58$ (SD $=1.73$) for BC at 15~kg, with no significant difference ($p = 0.302$). Thus, OC's biomechanical benefits under heavy loads came without a substantial increase in perceived exertion.

\section{Discussion}

\subsection{Surrogate Reward Models Training}

Surrogate predictions directly guide policy optimization. The TCN, MLP, and LSTM outperform the transformer-based models (Section~\ref{subsec:spinal_joint_estimator_training}), whose overfitting suggests that attention mechanisms are unnecessary for the short, structured temporal dependencies of symmetric lifting. The MLP's fluctuating validation performance indicates less stable optimization despite effective dropout regularization, while the LSTM's sequential computations lead to longer training and higher test error. The TCN thus combines stable convergence, competitive accuracy, computational efficiency, and scalability to more diverse datasets. It captures the expected relationships between assistance, payload, and spinal loads consistently across subjects (Figure~\ref{fig:Surrogate_Training}-A), despite some absolute prediction bias, partly due to the lack of subject-specific anthropometry; since the reward measures improvements relative to the baseline (Section~\ref{subsubsec:reward_formulation}), relative trends matter more than absolute loads.

For human-centered objectives, an MLP approximates the composite goodness landscape from \cite{prete2025computervisionbasedadaptivecontrol}, as simulated muscle activations are notoriously difficult to predict reliably and fail to capture comfort or user preference. Spinal joint moments provide a deterministic, physics-grounded optimization signal, but optimizing on them alone ignores the variability of human motor control and often drives assistance to uncomfortable maximums; combining both surrogates addresses this limitation (Section~\ref{sec:Discussion_RealWorldExperiments}). Finally, SGRL's modularity enables extension to new tasks (e.g., asymmetric or squat lifting) and objectives (e.g., knee load reduction) through task-specific surrogates, without modifying the RL pipeline.

\subsection{Residual Policy Learning and Validation}

The learned policy adapts assistance magnitude and timing to payload and lifting dynamics (Figure~\ref{fig:PolicyOpenSimPerformance}-A; \href{https://youtu.be/x5OnGbmKFt0}{CompositeGoodnessValidation}). At 5~kg, it mainly adjusts assistance at the beginning and end of the lifting cycle, remaining close to or below baseline around peak trunk flexion, while at 10 and 15~kg it increasingly targets peak flexion. It also delivers lower torques at higher lifting speeds and greater support at slower speeds, although this relationship is not explicitly encoded. Payload-specific Linear Mixed-Effects Models confirm this strategy: at 5~kg, mean load reductions did not differ significantly from baseline ($p = 0.389$), while peak assistance was significantly lower ($p < 0.001$); at 10 and 15~kg, the policy significantly outperformed the baseline in both mean and peak reductions ($p < 0.001$).

We attribute this behavior to biomechanical sensitivity and the reward formulation (Section~\ref{subsubsec:reward_formulation}). Additional torque may reduce spinal loads more effectively during moderate loading than near peak flexion, where its marginal benefit may diminish; the Gaussian-shaped reward further weakens this incentive as predictions deviate from the target, while composite goodness balances biomechanical efficacy with comfort and user preference, and residual learning and PPO keep these adaptations close to the validated controller. Optimal assistance thus appears to depend on musculoskeletal responses throughout the movement, which may inform future industrial and rehabilitation controllers.

\subsection{Real-World Experiments}
\label{sec:Discussion_RealWorldExperiments}

\subsubsection{Kinematic Invariance and the Exogenous MDP Formulation}

Although the exoskeleton structure does modify natural movement, OC produced kinematic changes comparable to BC (Figure~\ref{fig:PolicyRealWorldPerformance}-A; $\Delta$ROM, $p = 0.722$), with near-zero pelvis tilt $\Delta$ROM at 15~kg and only a practically minor, though significant, MAD increase ($p = 0.013$). Residual corrections thus refine assistance without substantially disrupting the user's movement, suggesting that the observed physiological effects are not explained solely by kinematic changes and supporting the action-independent state transition MDP formulation.

\subsubsection{Biomechanical Efficacy and Payload-Tailored Assistance}

The payload-dependent EMG crossover (Figure~\ref{fig:PolicyRealWorldPerformance}-B), with greater back-muscle reductions under BC at 5~kg ($p = 0.019$), comparable performance at 15~kg ($p = 0.686$), and OC turning the $11.45\%$ right ESL increase observed under BC into a $6.68\%$ reduction, reflects the policy's assistance profile, which adjusts torque throughout the lifting cycle rather than simply maximizing it at peak trunk flexion. Positive Rectus Femoris reductions under both controllers, generally from $19\%$ to $34\%$, suggest that spinal unloading does not systematically shift effort to the quadriceps.

Overall, EMG reductions, generally from 5\% to 34\% across muscles, place both controllers within the established range for active back-support exoskeletons, i.e., 12\% to 31\% mean erector spinae reductions for state-of-the-art devices during symmetric lifting \cite{ding2024novel} and 14\% to 40\% lower back reductions according to systematic reviews \cite{Ali}. Although SGRL does not aim to exceed these maximums in sheer magnitude, achieving this level of offloading confirms the physical reliability and validity of our surrogate-guided approach; more importantly, the policy achieves it through payload-aware assistance rather than brute-force maximum torque.

Simulated and real-world outcomes also differ markedly, despite the different populations (16 virtual versus 12 real-world subjects): simulated spinal moments showed clean, deterministic reduction trends with payload (Figure~\ref{fig:PolicyOpenSimPerformance}-B), whereas real-world EMG showed substantial inter-subject variability, signal noise, and neuromuscular adaptation. Training or evaluating solely on simulated spinal loads would yield deceptively clean results that might not translate to human variability, while relying solely on EMG makes isolating the mechanical efficacy of the exoskeleton difficult. By grounding the policy in the deterministic physics of spinal loads and refining it with empirical EMG and preference data, SGRL bridges the gap between simulated biomechanics and real-world human-robot interaction.

\subsubsection{The Performance-Transparency Trade-off and Modeling Discomfort}

OC received slightly but significantly lower Composite Comfort and Timing Assistance ratings than BC (both $p = 0.008$; Figure~\ref{fig:PolicyRealWorldPerformance}-C), suggesting a performance-transparency trade-off: data-driven torque adjustments may improve biomechanical outcomes while introducing perceptual friction with the current discomfort model. Nevertheless, OC maintained Composite Comfort near or above 4/5 at all payloads without significantly increasing Borg CR10 back exertion ($p = 0.302$), and at 15~kg its median Timing Assistance rating matched BC, with its upper quartile reaching 5/5. Thus, although users may prefer predictable assistance at lighter loads, SGRL's payload-aware adjustments remain acceptable under heavier conditions, while more accurate, dynamic discomfort models are needed to improve perceptual transparency.

\subsection{Limitations}

First, we evaluated the policy via offline trajectory translation rather than real-time closed-loop deployment. This was methodologically necessary at this stage, as inter-subject kinematic variability and online adaptation artefacts can obscure the subtle physiological effects of a new intervention, whereas standardized offline curves isolated the impact of the novel torque profiles with clean, repeatable metrics; safe real-time closed-loop deployment is the natural next step. Second, our surrogates and static-equilibrium mapping lack subject-specific anthropometric scaling (e.g., trunk mass, spinal lever arms, individual postural strategies); although they capture relative load-reduction trends, this may hinder personalization for users with extreme anthropometry, which we will address through parametric scaling of the exoskeleton model and surrogate inputs. Third, $D_{sim}$ is limited to symmetric sagittal-plane lifting, excluding asymmetric movements, axial rotation, and lateral bending, whose multidimensional spinal loads, including shear forces, require surrogates that estimate out-of-plane joint loads. Finally, surrogate reliability depends on training data coverage: reduced reliability near distribution boundaries, combined with PPO's clipped updates, implicitly discourages unsafe actions in poorly modeled regions, but may also exclude better strategies outside the represented state-action space, calling for broader datasets and more reliable surrogates to expand safe exploration.

\section{Conclusion and Future Work}

We introduced Surrogate-Guided Reinforcement Learning, an open-source, modular framework for computationally efficient policy optimization in wearable robotics. By framing policy synthesis as a data-driven optimization process that yields novel torque profiles, SGRL bridges the gap between rigid handcrafted heuristics and risky online reinforcement learning, balancing biomechanical effectiveness with human-centered objectives, and trains in under five hours on consumer-grade hardware without dedicated GPUs. Future work will address real-time hardware deployment, anthropometric personalization, and surrogates for asymmetric movements and multidimensional spinal loading, advancing toward context-aware assistance that balances biomechanical efficacy, safety, and user comfort.

\section*{Data \& Code Availability Statement}
This article has downloadable data available at
\href{https://zenodo.org/records/20693673?preview=1&token=eyJhbGciOiJIUzUxMiJ9.eyJpZCI6IjRhYzJjYzVmLWJiZTAtNDkwMS04YjAzLWM2YjdhYWMxNzYyYSIsImRhdGEiOnt9LCJyYW5kb20iOiJiYTBkZmRjNDZiZTExMTY3MTQ2N2MwMzFmNzVjNTMzOCJ9.RClJ-xhNXD3trwR4aT_0mF3LnFUHJrxSmXPMA2uDB1seSMF9AC66pBsmLeXNeK6KFnZmD_mbI1vHDkKx_rn9-w}{10.5281/zenodo.15125114}, provided by the authors. Further Supplementary Material on pipeline development details and shared code can be found at the following GitHub repository: \href{https://github.com/Andredp9/SGRL.git}{GitHubRepository}.

\section*{Conflict of Interests}
The authors declare that M.G. and F.B. hold shares in AGADE srl and AllyArm srl, and there were no further competing interests in the development of this research.

\vspace{-0.2cm}
\bibliographystyle{IEEEtran}
\bibliography{bibliography.bib}

\end{document}